\documentclass[10pt,twocolumn]{article}
\usepackage[letterpaper,margin=0.75in,columnsep=0.25in]{geometry}
\usepackage[T1]{fontenc}
\usepackage{newtxtext,newtxmath}
\usepackage{microtype,graphicx,booktabs,tabularx,array,amsmath,xcolor}
\usepackage{cite}
\usepackage{IEEEtrantools}
\usepackage{caption}
\usepackage{placeins,multicol}
\usepackage[colorlinks=true,allcolors=navy]{hyperref}
\definecolor{navy}{HTML}{183F61}
\newcommand{\piModel}{\ensuremath{\pi_{0.5}}}
\newcommand{\SV}{Smooth Velocity}
\newcommand{\MJ}{Min-Jerk}
\newcommand{\smalltable}{\small\setlength{\tabcolsep}{4pt}\renewcommand{\arraystretch}{1.12}}

\title{Gesture-in-the-Loop: Continuous and Compositional Human--Robot Interaction with Vision--Language--Action Policies}
\author{%
  Deng Liang, Jiayin Deng, Gongxin Yao, Ji Ge, Yongsheng Zhao,\\
  Ziyi Yang, Han Gao, Lei Zhao, and Baoping Cheng\textsuperscript{*}\\[3pt]
  \normalsize China Mobile (Hangzhou) Information Technology Co., Ltd., Hangzhou 310023, China\\[2pt]
  \footnotesize\texttt{\{\href{mailto:liangdeng@cmhi.chinamobile.com}{liangdeng}, \href{mailto:dengjiayin@cmhi.chinamobile.com}{dengjiayin}, \href{mailto:yaogongxin@cmhi.chinamobile.com}{yaogongxin}, \href{mailto:geji@cmhi.chinamobile.com}{geji}, \href{mailto:zhaoyongsheng@cmhi.chinamobile.com}{zhaoyongsheng},}\\
  \footnotesize\texttt{\href{mailto:yangziyi@cmhi.chinamobile.com}{yangziyi}, \href{mailto:gaohan@cmhi.chinamobile.com}{gaohan}, \href{mailto:zhaolei@cmhi.chinamobile.com}{zhaolei}, \href{mailto:chengbaoping@cmhi.chinamobile.com}{chengbaoping}\}@cmhi.chinamobile.com}\\[2pt]
  \footnotesize \textsuperscript{*}Corresponding author: Baoping Cheng}
\hypersetup{pdfauthor={Deng Liang, Jiayin Deng, Gongxin Yao, Ji Ge, Yongsheng Zhao, Ziyi Yang, Han Gao, Lei Zhao, Baoping Cheng},
  pdftitle={Gesture-in-the-Loop: Continuous and Compositional Human–Robot Interaction with Vision–Language–Action Policies}}
\date{}
\begin{document}
\bstctlcite{gilbibformat}
\raggedbottom
\makeatletter
\newcommand{\papertitleblock}{\begin{center}{\LARGE\bfseries\@title\par}\ifx\@author\@empty\else\smallskip{\large\begin{tabular}{c}\@author\end{tabular}\par}\fi\end{center}}
\makeatother
\twocolumn[{\papertitleblock\vspace{.15em}
\begin{center}\begin{minipage}{0.96\textwidth}\small
Abstract. Executing a predefined task \emph{for} a human is fundamentally different from interacting continuously \emph{with} one. Despite advances in vision--language--action (VLA) models, how learned behaviors can be composed and adapted as human intentions and physical conditions evolve during execution remains underexplored. We introduce Gesture-in-the-Loop (GiL), a paradigm in which natural human gestures provide ongoing visual guidance to VLA policies, enabling online interaction switching under semantic dynamics and dynamic interaction matching under physical dynamics. Through atomic-to-compositional learning, unified VLA policies fine-tuned solely on independent atomic demonstrations generalize to interaction sequences and mid-execution switches unseen during fine-tuning, without explicit gesture classifiers or symbolic skill routing. Asynchronous inference and constrained feedforward-PD action-chunk stitching support responsive and continuous execution. We establish GiL-Bench, comprising 2,608 real-robot evaluation units across four VLA backbones and three interaction suites, supported by 3,074 recorded demonstrations. Experiments reveal a competence--adaptability gap: two backbones with identical static grasp success (82.3\%) differ by 28.3 percentage points in mid-reach redirection. Across backbones, mean mid-execution gesture-switching success ranges from 81.3\% to 95.3\%, while reset-free four-gesture composition achieves 70.8\%--87.5\% success across all 24 tested permutations. Further results demonstrate adaptation to moving hands, direction-dependent contact switching, and improved task completion with asynchronous execution. Together, these findings highlight continuous interactive adaptation as a distinct dimension of VLA competence beyond fixed-goal task success.
\end{minipage}\end{center}
\begin{center}\begin{minipage}{.98\textwidth}
\centering\includegraphics[width=\linewidth]{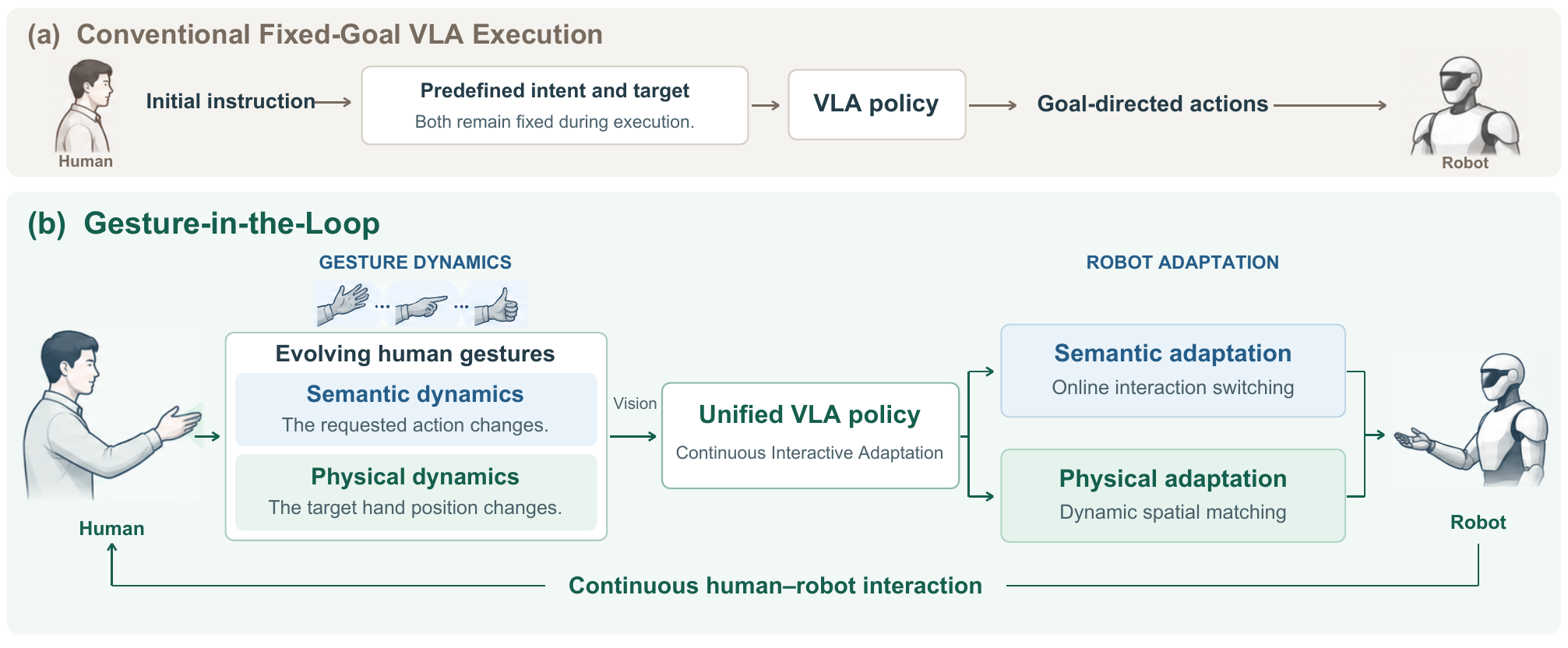}
\captionof{figure}{\textbf{Gesture-in-the-Loop (GiL).} A human partner can revise the requested interaction or its spatial target while the robot is moving. Semantic dynamics require \emph{online interaction switching}, whereas physical dynamics require \emph{dynamic interaction matching}, illustrated here by spatial matching to a moving hand. The visual stream carries these updates. The policy also receives the robot state and persistent instruction, as in Eq.~\eqref{eq:policy}.}\label{fig:f1}
\end{minipage}\end{center}\vspace{.5em}}]

\section{Introduction}

Robot manipulation is shifting from manually engineered pipelines for perception, planning, and control toward learned policies that map multimodal observations directly to robot actions. Recent vision--language--action (VLA) models, including RT-2, OpenVLA, the $\pi$ family, and GR00T, demonstrate how large-scale pretraining and robot demonstrations can support diverse manipulation skills within general-purpose policies~\cite{rt2,openvla,black2025pi0,pi05,gr00t}. By learning perception--action relationships from data, these models reduce the need for task-specific rules and handcrafted execution logic.

Yet executing a predefined task \emph{for} a human is fundamentally different from interacting continuously \emph{with} one. Conventional instruction-conditioned evaluations typically assume a fixed goal: the initial request establishes an objective that remains unchanged until task completion. In real-world human--robot interaction, by contrast, both human intentions and physical conditions can change while the robot is already in motion. A person may point to a different object during a reach, move or withdraw a receiving hand, or turn an intended handshake into a high-five. Such nonverbal cues arrive intermittently and asynchronously, shaped by the context of the ongoing interaction. Supporting such interaction requires policies that go beyond executing isolated instructions to compose and adapt learned behaviors online.

We introduce \textbf{Gesture-in-the-Loop (GiL)}, a paradigm in which natural human gestures provide ongoing visual guidance to VLA policies throughout execution (Fig.~\ref{fig:f1}). GiL distinguishes two complementary dimensions of interactive adaptation. \emph{Semantic dynamics} arise when the indicated target or requested interaction changes, requiring online interaction switching. \emph{Physical dynamics} arise when the position, orientation, or availability of the human hand changes, requiring dynamic interaction matching. These dynamics may occur independently or jointly within a continuous interaction. Through evolving gestures, the human partner can shape \emph{what the robot does, where it acts, and when an interaction proceeds}.

This paradigm raises three interconnected research questions: \textbf{(RQ1)} How does fixed-goal competence relate to interactive adaptability under evolving semantic and physical conditions? \textbf{(RQ2)} Can independent atomic demonstrations support reset-free composition and mid-execution switching unseen during fine-tuning? \textbf{(RQ3)} How do inference scheduling and action-chunk stitching affect command responsiveness, physical tracking, and interaction completion?

To investigate these questions, we explore atomic-to-compositional learning, separating the demonstration of individual interactions from their online organization at deployment. Building on VLA-RAIL~\cite{rail}, we combine asynchronous inference and temporal alignment with constrained feedforward-PD action-chunk stitching to incorporate updated predictions into ongoing motion. We establish \textbf{GiL-Bench}, a real-robot benchmark spanning three complementary interaction suites: continuous referential and physical interaction, atomic-to-compositional gesture interaction, and joint semantic--physical dynamics. Across four VLA backbones and two robot platforms, we examine how learned behaviors can be composed, redirected, and physically adapted during continuous human--robot interaction.

Our contributions are threefold:

\begin{itemize}
\item \textbf{Gesture-in-the-Loop paradigm.} We formulate continuous human--robot interaction with VLA policies under evolving semantic and physical dynamics, unifying online interaction switching and dynamic interaction matching through ongoing visual gesture guidance.
\item \textbf{Atomic-to-compositional learning with responsive execution.} We demonstrate that VLA policies fine-tuned solely on independent atomic demonstrations generalize to reset-free interaction sequences and mid-execution switches unseen during fine-tuning, without explicit gesture classifiers or symbolic skill routing. At execution time, we stitch updated action chunks into the active trajectory using feedforward-PD tracking with bounds on command velocity and acceleration.
\item \textbf{GiL-Bench and empirical characterization.} We establish a real-robot benchmark comprising 2,608 evaluation units across four VLA backbones and three interaction suites, supported by 3,074 recorded demonstrations. Our experiments reveal a competence--adaptability gap, distinguish sequential composition from mid-execution switching, and characterize dynamic interaction matching, direction-dependent contact switching, and execution-layer trade-offs.
\end{itemize}

\begin{figure*}[t]\centering
\includegraphics[width=\textwidth]{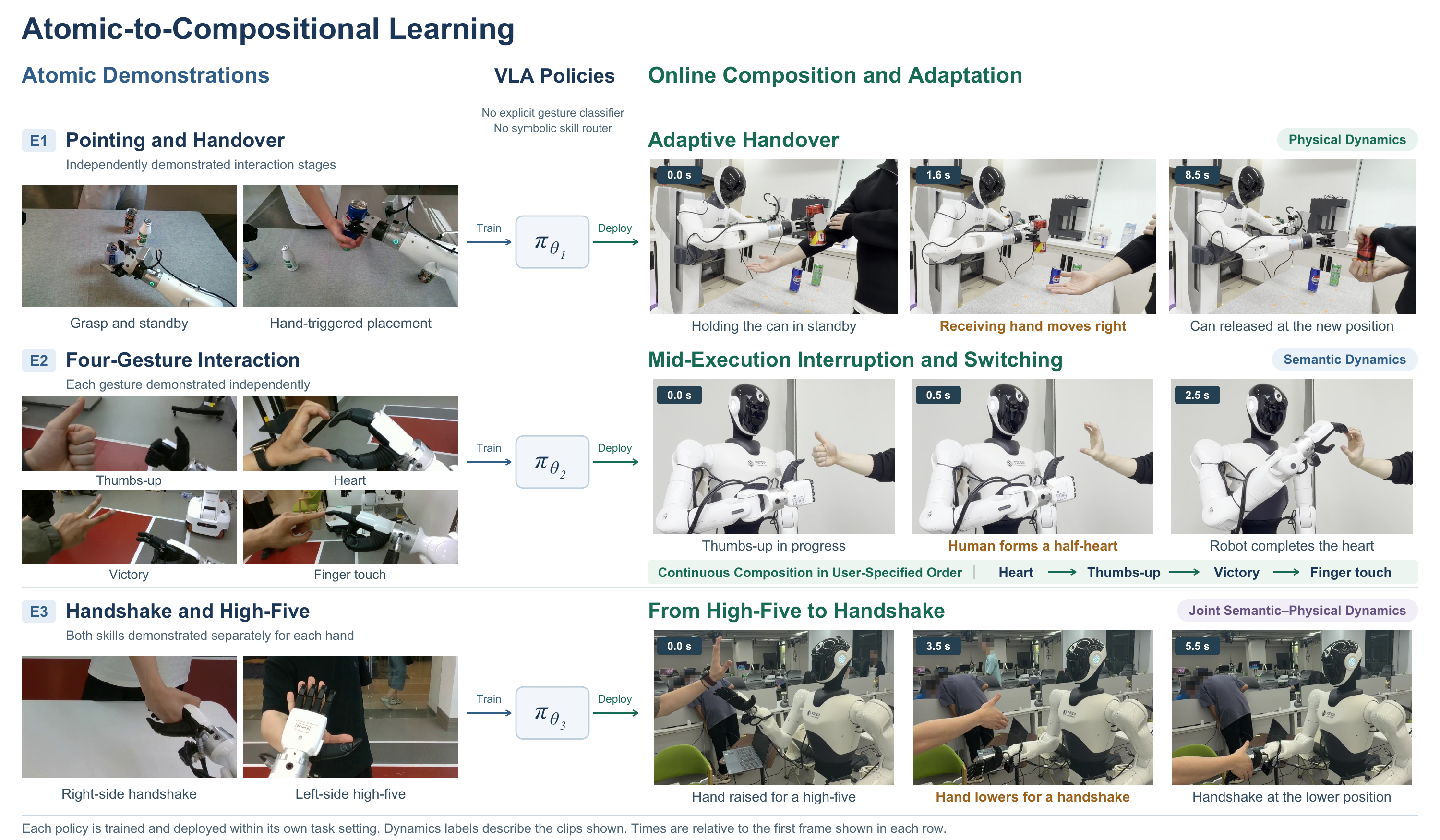}
\caption{\textbf{Multi-granularity atomic demonstrations and online composition.} Each row shows a unified policy trained and deployed within one setting: stage-level primitives composed during handover to a moving hand in E1 (top), skill-level primitives supporting mid-execution gesture interruption and reset-free four-step composition in E2 (middle; the four-action sequence strip comes from a separate rollout), and skill-and-side primitives supporting joint contact switching and spatial relocation in E3 (bottom). Timestamps are relative to the first displayed frame of each clip.}\label{fig:f2}
\end{figure*}

\section{Related Work}
\paragraph{General-purpose VLA policies.}
Pretrained VLA models transfer multimodal web and robot priors to diverse manipulation tasks by predicting actions conditioned on images, language, and proprioception~\cite{rt2,openvla,pi05,gr00t,gr00t15,gr00t16,gr00t17}. The $\pi_0$ flow model predicts continuous actions~\cite{black2025pi0}, while Octo provides an open-source generalist robot policy that can be adapted to new tasks and embodiments~\cite{octo2024}. Fixed-goal evaluations leave open how a policy will respond to a revised request during motion.

\paragraph{Visual gesture and gaze grounding.}
Recent approaches enrich visuomotor policies with nonverbal human cues. Point-VLA conditions manipulation on explicit image-space points~\cite{point}, while GIVE represents pointing via hand landmarks, a geometric fingertip ray, and a semantic description~\cite{give}. GesVLA learns embedded gesture representations~\cite{gesvla}, and DeicticVLA unifies linguistic and deictic prompts~\cite{deictic}. Beyond static target selection, Gaze2Act uses human gaze to disambiguate objects and dynamically steer actions as user intent shifts~\cite{gaze}. GiL uses successive visual cues to guide both skill selection and physical execution.

\paragraph{Online switching and HRI evaluation.}
Prior work selects reusable skills using language and learned affordances~\cite{ichter2023saycan} and learns skills across tasks through imitation~\cite{jang2022bcz}. CALVIN evaluates long-horizon language-conditioned manipulation~\cite{mees2022calvin}, while LIBERO evaluates knowledge transfer across tasks~\cite{libero}. SwitchVLA studies how a policy switches tasks when a new language instruction arrives during execution~\cite{switchvla}. In our experiments, the task-level language instruction remains fixed, while human gestures specify and revise the immediate interaction. Studies of object handovers characterize how partners coordinate where and when to exchange an object~\cite{cakmak,strabala2013handovers,ortenzi2021handovers}. Reactive movement primitives update delivery trajectories when the receiver moves~\cite{iori2023reactive}. Handshaking studies examine physical synchronization during contact~\cite{prasad2022handshaking}, and Social Humanoid generates whole-body responses to human movement~\cite{maluleke2026social}. HRIBench formalizes human roles and timing constraints in collaborative tasks~\cite{hribench}. GiL-Bench controls intervention timing and scores both redirection and physical completion on real robots.

\paragraph{Asynchronous action-chunk execution.}
Action Chunking with Transformers (ACT)~\cite{act} and Diffusion Policy~\cite{diffusion} predict multi-step action sequences, creating a tension between horizon commitment and reactivity when observations change mid-chunk. Real-Time Chunking conditions generation on committed action prefixes~\cite{rtc}, while training-time action conditioning and Legato incorporate continuation constraints during policy learning~\cite{trainrtc,legato}. At deployment, VLA-RAIL overlaps inference with execution and fuses successive chunks~\cite{rail}, while Control-Aware Command Generation formulates continuous command generation as a tracking control problem and accelerates execution through adaptive action skipping~\cite{cac}. Adaptive action chunking varies the execution horizon~\cite{liang2026adaptive}, and FlashVLA uses chunk-wise causal attention to decode a streaming action buffer, producing one executable chunk per inference step~\cite{li2026flashvla}. Online trajectory generation also provides established methods for motion updates under kinematic constraints~\cite{berscheid2021jerk}. Building on these advances, GiL investigates how a partner can compose, interrupt, and physically adapt independently demonstrated interactions through successive gestures, and how the execution pipeline affects the robot's response.

\section{Gesture-in-the-Loop Formulation and Learning}

\subsection{Continuous interaction formulation}
At observation time $t$ in our experiments, the robot receives camera images $I_t$, proprioceptive state $s_t$, and a persistent task-level instruction $\ell$. A VLA policy predicts an action chunk of horizon $H$:
\begin{equation}
A_t=\pi_\theta(I_t,s_t,\ell)=[a_{t,0},\ldots,a_{t,H-1}].
\label{eq:policy}
\end{equation}
While $\ell$ establishes the interaction domain, human gestures observed across successive frames $I_t$ specify and revise the immediate target or requested behavior. Let $g_t$ conceptually denote the active gesture condition, encompassing semantic intent and spatial reference. The policy receives visual evidence of $g_t$ directly through $I_t$. A change $g_{t_2}\ne g_{t_1}$ can occur either after the response to $g_{t_1}$ completes or while the robot is actively executing it.

Semantic dynamics alter the indicated target or requested interaction, whereas physical dynamics alter the position, orientation, or availability of the human hand. Joint semantic--physical dynamics involve changes in both dimensions during an interaction. These changes can occur together or in succession. For each backbone, we fine-tune a separate policy for each experimental suite. Within a suite, the same checkpoint handles all elementary interactions. Online adaptation arises from repeated closed-loop inference on updated visual observations combined with continuous trajectory replacement.

\begin{figure*}[t]\centering
\includegraphics[width=\textwidth]{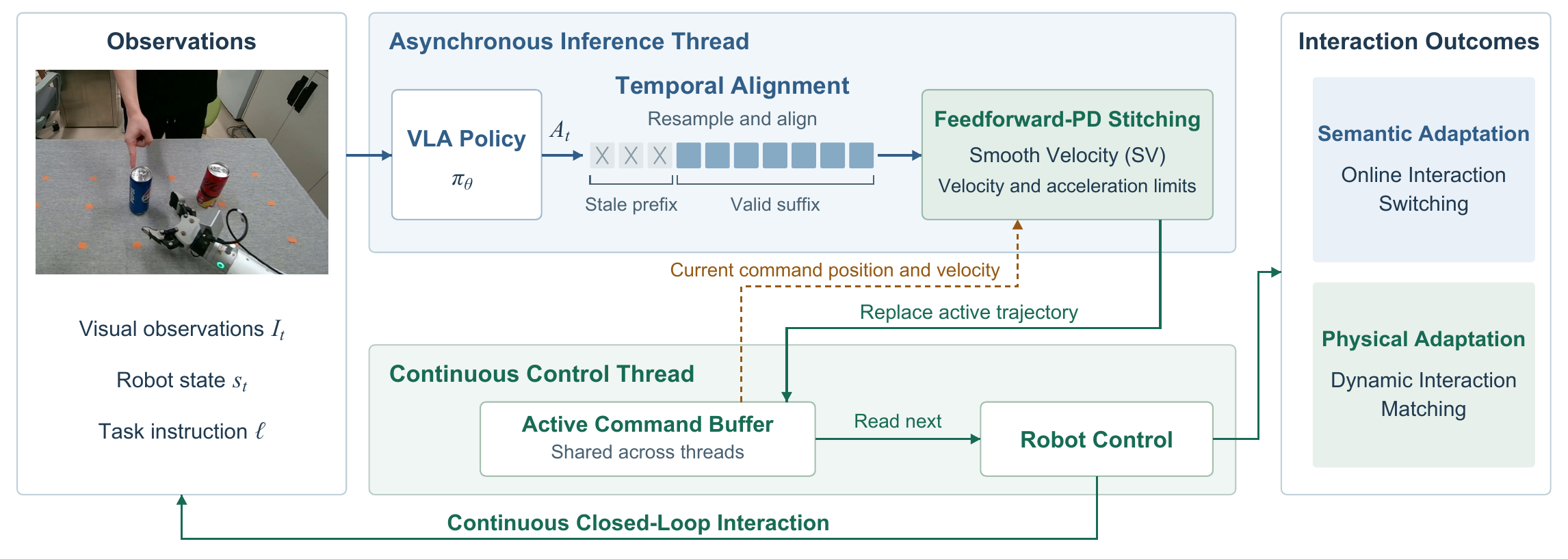}
\caption{\textbf{Interaction-responsive asynchronous execution.} The inference thread discards expired samples via temporal alignment and tracks the valid future reference from the active command state $(q_{\mathrm{cmd}}, v_{\mathrm{cmd}})$. It replaces the trajectory in the shared buffer while the control thread continuously dispatches commands.}\label{fig:f3}
\end{figure*}

\subsection{Multi-granularity atomic-to-compositional learning}
Atomic-to-compositional learning separates the acquisition of individual interactions from their organization at deployment. Each policy learns from independent demonstrations within its setting. At deployment, the partner determines the order and timing of the learned behaviors through visual cues. All fine-tuning sets exclude mid-execution switches and complete multi-step trajectories (Fig.~\ref{fig:f2}). The granularity of an atomic demonstration depends on the interaction setting.
\begin{itemize}
\item \textbf{Stage-level primitives (E1):} Object grasp-and-standby and hand-triggered delivery/placement are demonstrated as separate operational stages.
\item \textbf{Skill-level primitives (E2):} Four interactive gestures are demonstrated individually, spanning \emph{symbolic gestures} (S: thumbs-up, victory) and \emph{position-grounded gestures} (P: heart formation, fingertip matching), where the latter require spatial alignment with a human hand configuration.
\item \textbf{Skill-and-side primitives (E3):} Handshake and high-five contacts are demonstrated separately for left and right workspace sides with coordinated head orientation.
\end{itemize}

At deployment, the timing of the human cue determines the transition. An \textbf{online transition (interruption)} $b_i\rightarrow b_j$ begins when the participant cues $b_j$ after the robot has visibly initiated $b_i$ and before $b_i$ finishes; success requires completing the updated interaction $b_j$. A \textbf{continuous sequence} $b_{i_1}\rightarrow\cdots\rightarrow b_{i_n}$ cues each subsequent interaction after the preceding one finishes, requiring all $n$ interactions to succeed within a single episode without mandatory homing or policy resets. Both protocols use the same atomic training set. The timing of the new cue determines whether the policy inherits the previous skill's final posture or a motion still in progress.

\section[Interaction-Responsive Asynchronous Execution]{Interaction-Responsive\\Asynchronous Execution}

\subsection{Scheduling and temporal alignment}
With serialized inference and execution, a gesture that changes during a command segment can affect the next prediction only after that segment ends. In the VLA-RAIL pipeline~\cite{rail}, the inference thread acquires a fresh observation and requests the next chunk while the control thread continues to dispatch buffered commands (Fig.~\ref{fig:f3}). When the prediction returns, part of its horizon may already have elapsed. After fitting or resampling the chunk, the inference thread aligns it to the execution time before fusion.

Let $t_o$ be the local observation timestamp, $t_f$ the start of inter-chunk processing, and $\tau_i$ the relative timestamp of resampled reference sample $r_i$. For a chunk containing future samples, temporal alignment selects the first non-expired index:
\begin{equation}
i^\star=\min\{i:\tau_i>t_f-t_o\},
\label{eq:align}
\end{equation}
discarding earlier samples $i<i^\star$. The interval $t_f-t_o$ runs from the observation timestamp to the start of fusion and includes observation handling, communication, inference, and intra-chunk preprocessing. Fusion uses the remaining suffix of the prediction conditioned on $I_{t_o}$.

\subsection{Feedforward-PD Action-Chunk Stitching}
After a gesture change, the aligned reference can begin at a different position or velocity from the active command. Switching directly to that reference can produce an abrupt change in the command. Position feedback and velocity damping can smooth the transition, but the command may lag a moving target. We therefore use the reference velocity and acceleration as feedforward terms alongside proportional--derivative (PD) feedback. Open-RAIL~\cite{openrail} implements this constrained tracking rule as \SV{} (SV).\footnote{Smooth Velocity implementation: \url{https://github.com/CMCC-TAO/open-rail}.}

For each continuous joint under tracking control, stitching starts from the active command position and velocity:
\begin{equation}
q_0=q_{\mathrm{cmd}},\qquad v_0=v_{\mathrm{cmd}}.
\label{eq:init}
\end{equation}
Let $r_k$ denote the aligned reference suffix sampled at interval $h$, with finite-difference derivatives $\dot r_k$ and $\ddot r_k$. At each step $k$ and for each selected joint, the tracker computes a desired acceleration:
\begin{equation}
\tilde a_k=K_p(r_k-q_k)-K_dv_k+K_{f,v}\dot r_k+K_{f,a}\ddot r_k,
\label{eq:tracking}
\end{equation}
where the first two terms correct position error and damp the command velocity, and the last two follow the changing reference. Componentwise clipping limits command acceleration and velocity, and semi-implicit integration gives the replacement trajectory:
\begin{align}
a_k&=\operatorname{clip}(\tilde a_k,-a_{\max},a_{\max}),\label{eq:clipa}\\
v_{k+1}&=\operatorname{clip}(v_k+h a_k,-v_{\max},v_{\max}),\label{eq:clipv}\\
q_{k+1}&=q_k+h v_{k+1}.\label{eq:intq}
\end{align}
After speed clipping in Eq.~\eqref{eq:clipv}, the realized command acceleration is $a_k^{\mathrm{eff}}=(v_{k+1}-v_k)/h$. If consecutive velocities stay at the same speed limit, $a_k^{\mathrm{eff}}=0$ even when $a_k\ne0$. The inference thread writes the resulting positions to the shared buffer. The initial chunk uses intra-chunk processing directly, and stepwise commands such as gripper actions are handled separately.

\begin{figure}[tb]\centering
\includegraphics[width=.98\columnwidth]{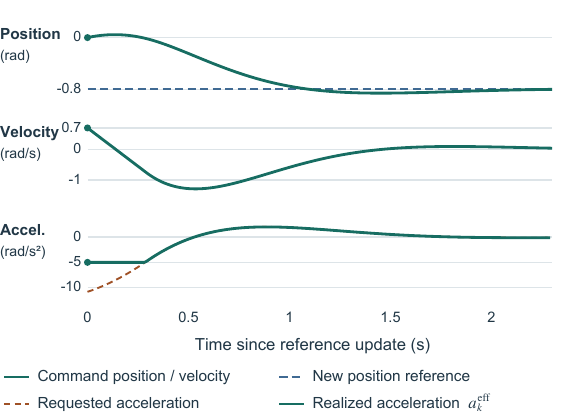}
\caption{\textbf{Smooth Velocity under target reversal.} At $t=0$ the joint command is at $0$\,rad with velocity $+0.7$\,rad/s when the reference changes to $-0.8$\,rad. The simulation uses $h=0.01$\,s, $v_{\max}=2$\,rad/s, and $a_{\max}=5$\,rad/s$^2$, with the default tracking gains in Appendix~\ref{app:gains}. The lower panel shows requested acceleration $\tilde a_k$ (dashed) and realized command acceleration $a_k^{\mathrm{eff}}=(v_{k+1}-v_k)/h$ (solid) after acceleration and speed clipping.}\label{fig:f4}
\end{figure}

For $h>0$ and $|v_0|\le v_{\max}$, Eqs.~\eqref{eq:clipa}--\eqref{eq:intq} give $|v_{k+1}|\le v_{\max}$ and $|v_{k+1}-v_k|\le a_{\max}h$. Each replacement trajectory starts from the command position and velocity sampled at the start of fusion. Acceleration is recomputed at each step, with no explicit jerk constraint. Figure~\ref{fig:f4} illustrates how \SV{} decelerates and reverses the commanded motion in response to a step change in the position reference.

\subsection{Execution configurations and the Min-Jerk baseline}
We first compare serialized inference and execution (Sync) with the asynchronous pipeline used throughout GiL-Bench (Async), which tracks each updated reference with \SV{}. We then hold asynchronous scheduling fixed and compare \SV{} with the Open-RAIL \MJ{} fusion rule.

The Open-RAIL \MJ{} rule combines an adaptive-duration minimum-jerk quintic transition between boundary states~\cite{flash} with linear blending into the reference tail (Appendix~\ref{app:implementation}). It selects a transition duration from the position, velocity, and acceleration mismatch between the active command and aligned reference, fits a quintic $p(t)$ matching $(q_0,v_0,a_0)$ and the reference boundary state at the transition endpoint, and blends the quintic into the aligned reference over the final portion of the window. For sample $j$ with normalized phase $u_j$ and polynomial duration $T$, the replacement position is
\begin{equation}
q_j=(1-\beta(u_j))p(Tu_j)+\beta(u_j)r_j,
\label{eq:mj}
\end{equation}
where $r_j$ is the corresponding reference sample. The blend weight $\beta(u_j)$ is zero through phase 0.7 by default and then increases linearly to one. \SV{} tracks each sample of the aligned reference under command-space velocity and acceleration limits.

\section{GiL-Bench and Experimental Setup}

\subsection{Platforms, demonstrations, and policy configuration}
\begin{table*}[t]\centering\smalltable
\caption{Robot settings and demonstration inventory. Counts describe the complete recorded collections. E3 contains 200 handshake and 200 high-five demonstrations, of which 193,881 frames remain after preprocessing.}\label{tab:platforms}
\begin{tabular}{@{}lllr rrr@{}}\toprule
Suite & Robot & Interaction & Action dim. & Subsets & Episodes & Raw frames\\\midrule
E1 & AgiBot G1 & Pointing and handover & 16 & 11 & 1,488 & 549,053\\
E2 & Ti5 T170c & Four gestures & 26 & 17 & 1,186 & 402,447\\
E3 & Ti5 T170c & Handshake and high-five & 29 & 6 & 400 & 201,761\\\midrule
Total & & & & 34 & 3,074 & 1,153,261\\\bottomrule
\end{tabular}\end{table*}

\begin{figure*}[t]\centering
\includegraphics[width=\textwidth]{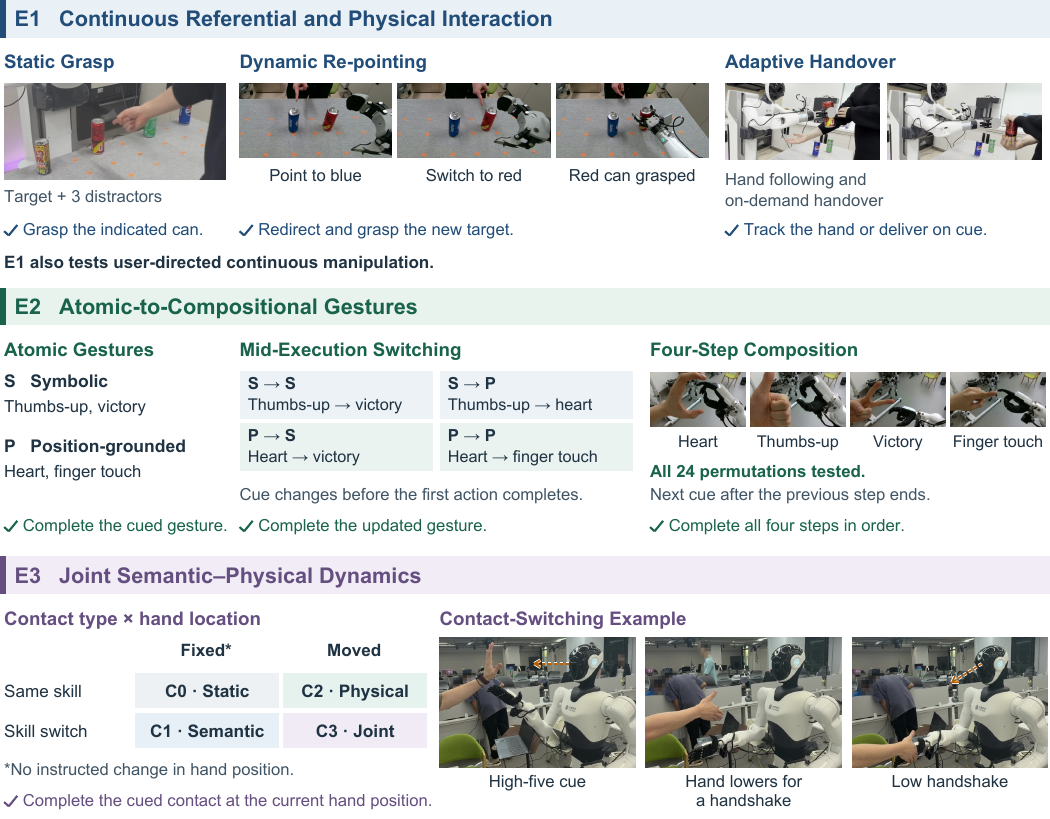}
\caption{\textbf{GiL-Bench protocols and success criteria.} Check marks indicate success criteria. E1 evaluates static grasp, dynamic re-pointing, adaptive handover (grouping hand following and on-demand handover; the handover task is pictured), and user-directed continuous manipulation. In the illustrated re-pointing trial, the participant switches from the blue can to the red can during the reach, and the robot grasps the red can. E2 evaluates four atomic gestures, one ordered switching pair per category, and all 24 four-step permutations. E3 varies contact type and hand location. In the contact-switching example, the partner lowers their hand from a high-five to a handshake. Dashed arrows indicate head orientation.}\label{fig:f5}
\end{figure*}

We fine-tune \piModel{}~\cite{pi05} and GR00T N1.5, N1.6, and N1.7~\cite{gr00t15,gr00t16,gr00t17} separately for each of three experimental suites, backed by 3,074 recorded episodes totaling 1,153,261 raw frames (Table~\ref{tab:platforms}). E1 uses an AgiBot G1 with two 7-DoF arms and grippers (16D). E2 uses a Ti5 T170c with 14 arm and 12 hand coordinates. The left arm and hand remain locked during inference. E3 extends this setup to 29D by activating three head joints so the robot can orient toward changing contact locations. Demonstrations are recorded at 30\,Hz and policies predict $H=50$-step chunks; low-level control rates and asynchronous chunk-update intervals operate independently of the 30\,Hz recording rate. All main benchmark evaluations use asynchronous inference with \SV{} tracking. Figure~\ref{fig:f5} summarizes the intervention protocols and success criteria across suites.

\subsection{E1: Continuous referential and physical interaction}
\textbf{Static pointing grasp (G1, 192 trials/model).} Across the $3\times8$ tabletop grid in Fig.~\ref{fig:workspace}c (Appendix~\ref{app:workspace}), four cans occupy alternating columns of a single row, leaving an empty site between neighbors. The participant points to one can, and each of the 24 grid sites is tested eight times. Success requires grasping the indicated can.

\textbf{Dynamic re-pointing (G2, 60 trials/model).} The participant points to an initial can and redirects to a second can after reaching begins but before grasp completion. The initial and updated targets occupy two sites in the same row or across rows 1 and 3, depending on the pair. Each of the six pairs in Fig.~\ref{fig:workspace}c is tested five times in each direction. On each trial, we score visible redirection toward the updated can and final grasp completion separately.

\textbf{Hand following (H1, 64 segments/model).} H1 tests tracking of left and right human hands moving forward, backward, left, and right (eight repetitions per hand and direction). A segment succeeds when the robot follows the indicated hand as it moves in the prescribed direction.

\textbf{On-demand handover (H2, 32 trials/model).} H2 comprises three protocols: moving-hand delivery (16 trials), standby (8 trials), and resumption (8 trials). Moving-hand delivery requires the robot to track the moving receiving hand and transfer the object. Standby requires the robot to retain the object while the receiving hand is withdrawn. In resumption trials, the robot first enters standby, then resumes delivery and completes the handover when the participant offers the receiving hand again.

\textbf{User-directed continuous manipulation (S1, 24 episodes/model).} Each model is tested on all six permutations of three objects, four times per order. The participant cues the first object by pointing and indicates each subsequent object only after the preceding operation ends. The policy receives no advance sequence specification and must complete all three operations in order without homing, policy resets, or checkpoint changes. Together, E1 contributes 372 evaluation units per model.

\subsection{E2: Atomic gestures, online switching, and composition}
\textbf{Atomic evaluation (64 trials/model)} tests thumbs-up (S), victory (S), heart formation (P, aligning the robot's half-heart with the participant's hand), and fingertip matching (P, bringing corresponding fingertips together) across four image regions with four repetitions each. Success is scored per trial and includes the required spatial alignment for position-grounded gestures.

\textbf{Mid-execution switching (64 trials/model)} tests one ordered pair per category---thumbs-up$\rightarrow$victory (S$\rightarrow$S), thumbs-up$\rightarrow$heart (S$\rightarrow$P), heart$\rightarrow$victory (P$\rightarrow$S), and heart$\rightarrow$fingertip (P$\rightarrow$P)---16 times each. The second gesture is presented after the robot visibly initiates the first response and before its completion; success requires completing the new gesture.

\textbf{Continuous four-step composition (24 episodes/model)} executes all $4!=24$ four-gesture permutations once per model, issuing each next gesture after the prior response completes. An episode succeeds only if all four interactions succeed sequentially without resets, bringing E2 to 152 units per model.

\subsection{E3: Joint semantic--physical dynamics}
E3 evaluates handshake and high-five across four conditions (128 units/model). In \textbf{C0}, intent and hand location stay fixed (64 trials). \textbf{C1} tests mid-execution switching between handshake$\rightarrow$high-five and high-five$\rightarrow$handshake while minimizing unrelated hand translation (eight trials per direction, 16 total). \textbf{C2} keeps contact type fixed and tests hand motion within the left side, within the right side, left-to-right, and right-to-left (four trials per contact-motion combination, 32 total). In \textbf{C3}, the participant switches contact type on the same side after the initial response begins. Once the robot completes the updated contact, the participant moves the hand to the opposite side while maintaining the new contact type (two contact orders $\times$ two cross-side directions $\times$ four repetitions, 16 total). Success requires completing the indicated contact at the current hand position. In C3, the robot must complete the updated contact on the original side and again after cross-side relocation.

\begin{figure*}[t]\centering
\includegraphics[width=.95\textwidth]{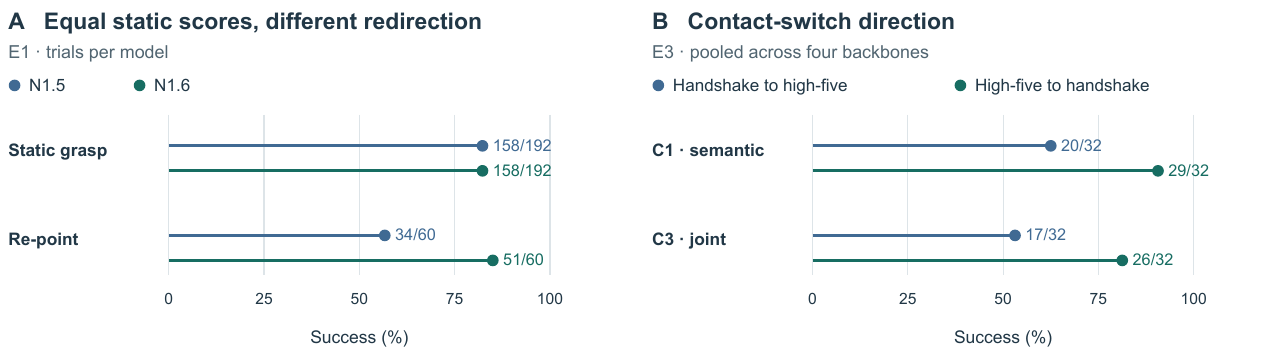}
\caption{\textbf{Interactive adaptation across redirected targets and contact directions.} (A) GR00T N1.5 and N1.6 achieve identical static grasp counts (158/192) but redirect in 34/60 and 51/60 trials, respectively. Table~\ref{tab:e1} reports final grasp success on those trials. (B) Across four backbones (eight trials per direction per model), trials beginning with a handshake-to-high-five switch succeeded less often than those beginning with the reverse switch, both on the original side (C1) and when a second contact on the opposite side was required (C3).}\label{fig:f6}
\end{figure*}

\subsection{Outcome and diagnostic measures}
Task success is $100N_{\mathrm{success}}/N_{\mathrm{trials}}$. Here, $N_{\mathrm{trials}}$ counts protocol-specific evaluation units: trials, episodes, or motion segments. Across four backbones, GiL-Bench totals $4\times(372+152+128)=2{,}608$ evaluation units, counting each G2 trial once while reporting its redirection and grasp rates separately.

Section~7 compares execution configurations on the same 24 four-gesture orders and on a re-pointing subset. The asynchronous four-step scores also appear in Table~\ref{tab:e2}. Timing and tracking diagnostics come from separate recordings (Appendix~\ref{app:diagnostics}). In diagnostic recordings, for a human cue onset bracketed within $[t_h^-,t_h^+]$ and a detected command onset $t_c$, command-onset delay satisfies
\begin{equation}
L^-_{\mathrm{cmd}}=t_c-t_h^+,\qquad L^+_{\mathrm{cmd}}=t_c-t_h^-,
\label{eq:latency}
\end{equation}
where $L^-_{\mathrm{cmd}}\leq t_c-t_h\leq L^+_{\mathrm{cmd}}$ for a true cue onset $t_h\in[t_h^-,t_h^+]$. We measure command-onset delay ($L^-_{\mathrm{cmd}}$) and cue-to-90\% time ($T_{90}$) from the latest annotated cue time $t_h^+$. Both are lower bounds relative to the true cue onset. Rise time spans the 10\% and 90\% crossings of command progress. Appendix~\ref{app:measurement} defines projected overshoot and the lag-compensated command-to-state RMS tracking residual.

\section{Characterizing Interactive Adaptation}

\subsection{The competence--adaptability gap (E1)}
GR00T N1.5 and N1.6 each grasped the indicated can in 158/192 static trials (82.3\%). Their performance diverged when the participant changed the target during the reach: N1.5 turned toward the new can in 34/60 trials, compared with 51/60 for N1.6, a difference of 28.3 percentage points (Table~\ref{tab:e1}, Fig.~\ref{fig:f6}A).

Across all four backbones, final grasp rates were lower than redirection rates. For example, N1.6 and \piModel{} both turned toward the updated can in 51/60 trials, yet N1.6 grasped it in 37/60 trials and \piModel{} in 48/60. The first comparison separates fixed-goal grasping from redirection. The second separates redirection from physical completion of the updated request.

Each of the four backbones met the condition-specific handover criterion in all 32 H2 trials. Success ranged from 87.5\% to 96.9\% on hand-following segments (H1) and from 83.3\% to 91.7\% on complete three-step episodes (S1).

\begin{table}[t]\centering\smalltable
\caption{E1 referential and physical interaction success (\%). Counts ($n$) are per model. The two re-pointing rows score redirection and final grasp on the same 60 trials; hand following spans 64 motion segments. On-demand handover comprises 16 moving-hand, eight standby, and eight resumption trials.}\label{tab:e1}
\setlength{\tabcolsep}{3.2pt}\begin{tabular}{@{}lrrrr@{}}\toprule
Protocol ($n$) & \piModel & N1.5 & N1.6 & N1.7\\\midrule
Static grasp (192) & 87.0 & 82.3 & 82.3 & 84.4\\
Re-point: turn (60) & 85.0 & 56.7 & 85.0 & 80.0\\
Re-point: grasp (60) & 80.0 & 46.7 & 61.7 & 63.3\\
Following (64) & 96.9 & 87.5 & 93.8 & 93.8\\
Handover (32) & 100.0 & 100.0 & 100.0 & 100.0\\
Three-step (24) & 91.7 & 83.3 & 83.3 & 87.5\\\bottomrule
\end{tabular}\end{table}

\subsection{Sequential composition versus mid-execution interruption (E2)}
E2 varies the moment at which the next gesture is cued. When the participant waited for each response to finish, policies fine-tuned solely on independent atomic demonstrations completed 17--21 of the 24 four-gesture orders without a reset (Table~\ref{tab:e2}). The participant cued one gesture at a time.

\begin{table}[!htbp]\centering\smalltable
\caption{E2 atomic gesture, mid-execution switching, and four-step sequence success (\%). Each model performs 16 trials per atomic gesture, 16 per switch pair (S$\to$S: thumbs-up$\to$victory; S$\to$P: thumbs-up$\to$heart; P$\to$S: heart$\to$victory; P$\to$P: heart$\to$fingertip), and all 24 four-step permutations. S = symbolic; P = position-grounded.}\label{tab:e2}
\setlength{\tabcolsep}{3.2pt}\begin{tabular}{@{}lrrrr@{}}\toprule
Interaction & \piModel & N1.5 & N1.6 & N1.7\\\midrule
Heart (P) & 100.0 & 100.0 & 93.8 & 100.0\\
Thumbs-up (S) & 100.0 & 100.0 & 100.0 & 100.0\\
Fingertip (P) & 87.5 & 68.8 & 81.3 & 87.5\\
Victory (S) & 87.5 & 87.5 & 93.8 & 100.0\\
Atomic mean & 93.8 & 89.1 & 92.2 & 96.9\\\midrule
S$\to$S & 81.3 & 87.5 & 93.8 & 100.0\\
S$\to$P & 100.0 & 87.5 & 87.5 & 93.8\\
P$\to$S & 87.5 & 81.3 & 93.8 & 100.0\\
P$\to$P & 87.5 & 68.8 & 81.3 & 87.5\\
Switch mean & 89.1 & 81.3 & 89.1 & 95.3\\\midrule
Four-step (24) & 79.2 & 70.8 & 79.2 & 87.5\\\bottomrule
\end{tabular}\end{table}

When the second cue arrived during the first response, mean switching success ranged from 81.3\% to 95.3\% across backbones. N1.7 completed all 16 trials for each of the two switches ending in victory. Heart-to-fingertip was the lowest-scoring switch for all three GR00T backbones. For N1.5, both heart-to-fingertip switching and isolated fingertip matching succeeded in 11/16 trials, suggesting that the difficulty of fingertip matching may also contribute to switching failures. The same atomic fine-tuning data supported two forms of generalization. In a sequence, the next gesture began from the posture left by a completed skill. During a switch, the cue arrived while the robot was still moving toward the previous goal. The participant supplied both the next request and its timing in each case.

\subsection{Joint dynamics and direction-dependent adaptation (E3)}
Combining contact-type switching with subsequent cross-side relocation (C3) yielded the lowest success rate for each of the four backbones (Table~\ref{tab:e3}). Success under a single change varied across models. For \piModel{}, success was 29/32 when the same contact moved (C2), but 9/16 when the requested contact changed with no instructed hand displacement (C1). N1.7 reached 93.8\% in both C1 and C2.

The direction of the switch mattered in both conditions (Fig.~\ref{fig:f6}B). Across backbones, high-five to handshake succeeded in 29/32 semantic-only trials, compared with 20/32 for handshake to high-five. When the contact switch was followed by cross-side relocation, the corresponding counts were 26/32 and 17/32. Each direction recorded three fewer successes under joint dynamics. The observed gap was 9/32 (28.1 percentage points) in both conditions. Thus the two switch directions differed even on the original side, and completing either transition followed by a second contact on the opposite side proved harder in these trials.

\begin{table}[!htbp]\centering\smalltable
\caption{E3 contact interaction success (\%) across static, semantic, physical, and joint conditions. Counts ($n$) are trials per model.}\label{tab:e3}
\setlength{\tabcolsep}{3.2pt}\begin{tabular}{@{}lrrrr@{}}\toprule
Condition ($n$) & \piModel & N1.5 & N1.6 & N1.7\\\midrule
C0: Static (64) & 93.8 & 81.3 & 93.8 & 98.4\\
C1: Semantic (16) & 56.3 & 75.0 & 81.3 & 93.8\\
C2: Physical (32) & 90.6 & 75.0 & 90.6 & 93.8\\
C3: Joint (16) & 50.0 & 62.5 & 75.0 & 81.3\\\bottomrule
\end{tabular}\end{table}

\FloatBarrier
\section{Execution Dynamics Analysis}\label{sec:execution_analysis}
\begin{figure*}[t]\centering
\includegraphics[width=.96\textwidth]{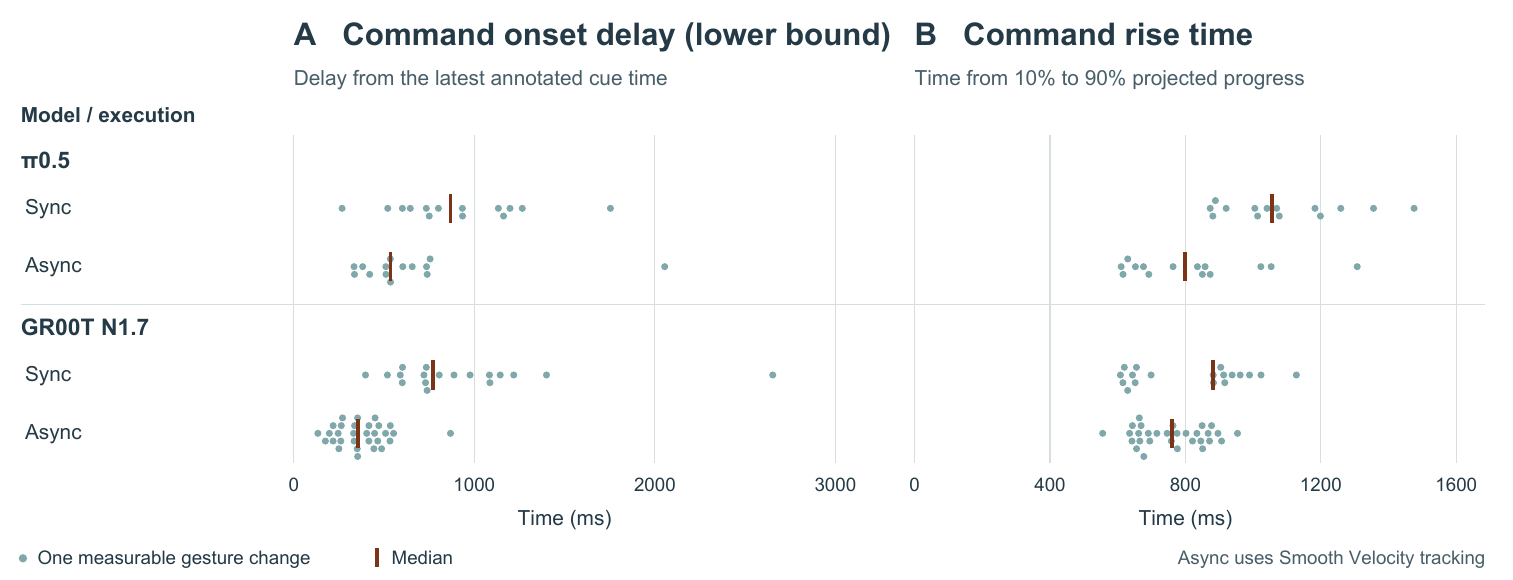}
\caption{\textbf{Command response during synchronous and asynchronous execution.} Each dot is a measurable gesture change. Panel A shows the lower bound on command-onset delay; panel B shows the interval from 10\% to 90\% command progress. Vertical marks indicate within-recording medians. The asynchronous pipeline uses \SV{} tracking. Arithmetic means appear in Table~\ref{tab:onset}.}\label{fig:f7}
\end{figure*}

\subsection{Synchronous versus asynchronous execution}
We compare serialized execution (Sync) with the asynchronous pipeline (Async+SV, abbreviated Async), which aligns chunks and tracks them with \SV{}. On the same 24 gesture orders, completion rose from 10/24 to 19/24 for \piModel{} and from 11/24 to 21/24 for N1.7 (Table~\ref{tab:success}). Both models also grasped the updated can more often on the re-pointing subset.

\begin{table}[!htbp]\centering\smalltable
\caption{Task success for Sync and Async (\%). Re-point grasp measures final grasp of the updated target on the configuration subset, reported in aggregate. Four-step success uses the same 24 orders per configuration. $\Delta$ is the difference in percentage points.}\label{tab:success}
\setlength{\tabcolsep}{3.4pt}\begin{tabular}{@{}llrrr@{}}\toprule
Model & Task & Sync & Async & $\Delta$\\\midrule
\piModel & Re-point grasp & 30.0 & 80.0 & +50.0\\
N1.7 & Re-point grasp & 20.0 & 60.0 & +40.0\\
\piModel & Four-step & 41.7 & 79.2 & +37.5\\
N1.7 & Four-step & 45.8 & 87.5 & +41.7\\\bottomrule
\end{tabular}\end{table}

In separate digit-gesture diagnostic recordings, median logged chunk-update intervals fell from about 1.1\,s with Sync to 306\,ms for \piModel{} and 154\,ms for N1.7 with Async (Table~\ref{tab:timing}). For measurable gesture changes, median command-onset lower bounds fell from 868 to 535\,ms and from 772 to 354\,ms, respectively (Fig.~\ref{fig:f7}). One \piModel{} transition under Async exceeded 2\,s. With stricter cue visibility, the mean lower bound on command-onset delay remained smaller with Async for both models (Appendix~\ref{app:visible}). Mean cue-to-90\% times fell by about half a second for both models (Table~\ref{tab:onset}). The N1.7 finger tracking residual was 11.3 hardware units (0--1000 scale) in both modes (Table~\ref{tab:finger}). With Async, both models also redirected arm commands earlier on average in the can-reaching recordings (Table~\ref{tab:bottle}).

Across both backbones, smaller measured lower bounds on command-onset delay accompanied higher task completion in the separate benchmark trials. The comparison evaluates asynchronous scheduling, temporal alignment, and constrained action-chunk stitching together. We next hold scheduling fixed to examine how the stitching rule affects the response.

\begin{table}[t]\centering\smalltable
\caption{Mean command response for Sync and Async during gesture switching. Onset is the arithmetic mean of $L^-_{\mathrm{cmd}}$ in Eq.~\eqref{eq:latency}, Rise is the 10--90\% interval, $T_{90}$ is cue to 90\% progress (all in ms), and OS is projected overshoot (\%).}\label{tab:onset}
\setlength{\tabcolsep}{2.6pt}\begin{tabular}{@{}llrrrr@{}}\toprule
Model & Mode & Onset & Rise & $T_{90}$ & OS\\\midrule
\piModel & Sync & 907 & 1,089 & 2,310 & 8.6\\
\piModel & Async & 651 & 817 & 1,780 & 5.2\\
N1.7 & Sync & 938 & 814 & 1,933 & 5.9\\
N1.7 & Async & 376 & 759 & 1,422 & 5.7\\\bottomrule
\end{tabular}\end{table}

\subsection{Smooth Velocity versus Min-Jerk under asynchronous inference}\label{sec:fusion}
We compare fusion rules under asynchronous inference using task-specific benchmark leaders. \piModel{} had the highest static grasp and final re-point grasp rates (87.0\% and 80.0\%, Table~\ref{tab:e1}), and GR00T N1.7 had the highest mean gesture switching success (95.3\%, Table~\ref{tab:e2}).

\paragraph{Pointing-guided reaching (\piModel{}).}
The arm command began redirecting 607\,ms after the cue on average with Smooth Velocity and 521\,ms with Min-Jerk (Table~\ref{tab:bottle}). With SV, the lag-compensated tracking residual was 2.3\,mm at a mean reaching speed of 109\,mm/s. With MJ, it was 8.4\,mm at 151\,mm/s. The reaching speeds therefore differed between the two residual measurements.

\paragraph{Gesture switching (GR00T N1.7).}
The mean command-onset lower bound was 155\,ms shorter with Smooth Velocity. Min-Jerk traversed the 10--90\% interval 104\,ms faster, with lower projected overshoot and a smaller lag-aligned finger tracking residual. Mean cue-to-90\% time was 1,422\,ms with SV and 1,450\,ms with MJ, a difference of 28\,ms. In the separate four-step task, SV completed 21 of the 24 orders and MJ completed 19 (Table~\ref{tab:fusion}).

\par\medskip\noindent\begin{minipage}{\columnwidth}\centering\smalltable
\captionsetup{type=table}\caption{Gesture responses under asynchronous inference on GR00T N1.7. The task trials and digit-gesture recordings were collected separately. Command timing and overshoot are means over measurable gesture changes. Finger RMS is computed from lag-aligned motion samples.}\label{tab:fusion}
\setlength{\tabcolsep}{2.6pt}
\begin{tabular}{@{}lrr@{}}\toprule
Measure & Smooth Velocity & Min-Jerk\\\midrule
Four-step completion & 21/24 (87.5\%) & 19/24 (79.2\%)\\\midrule
Onset lower bound (ms) & 376 & 531\\
10--90\% rise time (ms) & 759 & 655\\
Cue to 90\% (ms) & 1,422 & 1,450\\
Projected overshoot (\%) & 5.7 & 3.1\\
Finger RMS (hardware units) & 11.3 & 8.8\\\bottomrule
\end{tabular}\end{minipage}\par\medskip

Under asynchronous inference, the two stitching rules exhibit different trade-offs among command responsiveness, physical tracking, and interaction completion. For N1.7, the shorter rise time and lower tracking residual observed with Min-Jerk do not coincide with higher four-step completion. These results motivate evaluating stitching mechanisms through both trajectory-level diagnostics and interaction outcomes.

\section{Discussion and Limitations}
\paragraph{Interactive adaptability beyond fixed-goal competence.}
When a partner revises a request, a trial has two observable outcomes: whether the robot leaves the original target and whether it completes the new request. A final grasp score alone groups a robot that continues its original reach with one that turns toward the correct object but fails to secure it. Recording both outcomes makes the point of failure visible and explains why a static grasp score can give an incomplete account of interaction performance.

\paragraph{From atomic learning to online behavior organization.}
An independent demonstration specifies how to perform an interaction while leaving open what should precede or follow it. In GiL, the partner supplies that missing information at deployment. The same gesture can initiate the next skill after completion or interrupt a movement in progress. Physical cues can also govern the timing of a single skill: during delivery, a moving hand updates the destination, withdrawal calls for waiting, and offering the hand again calls for transfer.

\paragraph{The role of interaction dynamics.}
A handshake and a high-five leave the arm and hand in different configurations. Reporting a single average over both switch directions would hide the directional gap that persisted when a second contact was required across the workspace. For contact tasks, the starting interaction, requested contact, and required relocation help specify the difficulty of a trial.

\paragraph{Interactive competence depends on execution.}
A checkpoint determines what action chunk is predicted from an observation. The execution pipeline determines when that prediction can change the commands and how the robot moves toward the revised target. The two comparisons in Section~\ref{sec:execution_analysis} show why this distinction matters: changing the full pipeline affected completion with the same checkpoints, and changing only the stitching rule favored different outcomes in the command and task measurements. Reporting the execution configuration alongside policy success makes those comparisons interpretable.

\paragraph{Limitations.}
The experiments cover a defined gesture repertoire on two robot platforms, with a separate policy fine-tuned for each setting. Each E2 switching category uses one ordered gesture pair, so performance also reflects the difficulty of the individual gestures. In E3, contact switches change the hand configuration and cross-side motion changes the camera view. The Sync--Async comparison varies the execution pipeline as a whole. Gesture timing estimates describe measurable changes within one continuous multi-cue recording per model and configuration. Repeated recordings and a wider range of transitions would allow variability across sessions and gesture pairs to be estimated.

\section{Conclusion}
Gesture-in-the-Loop lets a human partner organize learned robot behaviors during execution. Gestures can revise the requested interaction, move its physical target, or determine when it should proceed. Policies fine-tuned on independent atomic demonstrations completed reset-free sequences and mid-execution switches absent from fine-tuning, while asynchronous inference and constrained action-chunk stitching incorporated updated predictions during motion. GiL-Bench exposed differences in redirection among policies with equal static grasp success, directional differences in contact switching, and changes in completion across execution configurations. These findings identify continuous interactive adaptation as a dimension of VLA competence that can be evaluated from the moment a person revises a request through the physical outcome of that revision.

\bibliographystyle{IEEEtran}
\bibliography{references}

@inproceedings{openvla,
  title = {{OpenVLA: An Open-Source Vision-Language-Action Model}},
  author = {Kim, Moo Jin and Pertsch, Karl and Karamcheti, Siddharth and Xiao, Ted and Balakrishna, Ashwin and Nair, Suraj and Rafailov, Rafael and Foster, Ethan P and Sanketi, Pannag R and Vuong, Quan and Kollar, Thomas and Burchfiel, Benjamin and Tedrake, Russ and Sadigh, Dorsa and Levine, Sergey and Liang, Percy and Finn, Chelsea},
  year = {2025},
  pages = {2679--2713},
  volume = {270},
  booktitle = {Proceedings of The 8th Conference on Robot Learning},
  series = {Proceedings of Machine Learning Research},
  eprint = {2406.09246},
  archivePrefix = {arXiv},
  note = {\href{https://proceedings.mlr.press/v270/kim25c.html}{PMLR}}
}

@inproceedings{pi05,
  title = {{$\pi_{0.5}$: a Vision-Language-Action Model with Open-World Generalization}},
  author = {Black, Kevin and Brown, Noah and Darpinian, James and Dhabalia, Karan and Driess, Danny and Esmail, Adnan and Equi, Michael Robert and Finn, Chelsea and Fusai, Niccolo and Galliker, Manuel Y. and Ghosh, Dibya and Groom, Lachy and Hausman, Karol and Ichter, Brian and Jakubczak, Szymon and Jones, Tim and Ke, Liyiming and LeBlanc, Devin and Levine, Sergey and Li-Bell, Adrian and Mothukuri, Mohith and Nair, Suraj and Pertsch, Karl and Ren, Allen Z. and Shi, Lucy Xiaoyang and Smith, Laura and Springenberg, Jost Tobias and Stachowicz, Kyle and Tanner, James and Vuong, Quan and Walke, Homer and Walling, Anna and Wang, Haohuan and Yu, Lili and Zhilinsky, Ury},
  year = {2025},
  pages = {17--40},
  volume = {305},
  booktitle = {Proceedings of The 9th Conference on Robot Learning},
  series = {Proceedings of Machine Learning Research},
  eprint = {2504.16054},
  archivePrefix = {arXiv},
  note = {\href{https://proceedings.mlr.press/v305/black25a.html}{PMLR}}
}

@misc{gr00t,
  title = {{GR00T N1: An Open Foundation Model for Generalist Humanoid Robots}},
  author = {{NVIDIA} and Bjorck, Johan and Castañeda, Fernando and Cherniadev, Nikita and Da, Xingye and Ding, Runyu and Fan, Linxi "Jim" and Fang, Yu and Fox, Dieter and Hu, Fengyuan and Huang, Spencer and Jang, Joel and Jiang, Zhenyu and Kautz, Jan and Kundalia, Kaushil and Lao, Lawrence and Li, Zhiqi and Lin, Zongyu and Lin, Kevin and Liu, Guilin and Llontop, Edith and Magne, Loic and Mandlekar, Ajay and Narayan, Avnish and Nasiriany, Soroush and Reed, Scott and Tan, You Liang and Wang, Guanzhi and Wang, Zu and Wang, Jing and Wang, Qi and Xiang, Jiannan and Xie, Yuqi and Xu, Yinzhen and Xu, Zhenjia and Ye, Seonghyeon and Yu, Zhiding and Zhang, Ao and Zhang, Hao and Zhao, Yizhou and Zheng, Ruijie and Zhu, Yuke},
  year = {2025},
  eprint = {2503.14734},
  archivePrefix = {arXiv},
  doi = {10.48550/arXiv.2503.14734},
  howpublished = {\href{https://arxiv.org/abs/2503.14734}{arXiv:2503.14734}}
}

@misc{rail,
  title = {{VLA-RAIL: A Real-Time Asynchronous Inference Linker for VLA Models and Robots}},
  author = {Zhao, Yongsheng and Zhao, Lei and Cheng, Baoping and Yao, Gongxin and Wen, Xuanzhang and Gao, Han},
  year = {2025},
  eprint = {2512.24673},
  archivePrefix = {arXiv},
  doi = {10.48550/arXiv.2512.24673},
  howpublished = {\href{https://arxiv.org/abs/2512.24673}{arXiv:2512.24673}}
}

@misc{point,
  title = {{Point What You Mean: Visually Grounded Instruction Policy}},
  author = {Yu, Hang and Zhao, Juntu and Liu, Yufeng and Li, Kaiyu and Ma, Cheng and Zhang, Di and Hu, Yingdong and Chen, Guang and Xie, Junyuan and Guo, Junliang and Zhao, Junqiao and Gao, Yang},
  year = {2025},
  eprint = {2512.18933},
  archivePrefix = {arXiv},
  doi = {10.48550/arXiv.2512.18933},
  howpublished = {\href{https://arxiv.org/abs/2512.18933}{arXiv:2512.18933}}
}

@misc{give,
  title = {{GIVE: Grounding Human Gestures in Vision-Language-Action Models}},
  author = {Liu, Pengfei and Li, Gen and Fan, Junqiao and Ma, Boyu and Jia, Jindou and Xiao, Yang and Yang, Jianfei},
  year = {2026},
  eprint = {2606.13435},
  archivePrefix = {arXiv},
  doi = {10.48550/arXiv.2606.13435},
  howpublished = {\href{https://arxiv.org/abs/2606.13435}{arXiv:2606.13435}}
}

@misc{gesvla,
  title = {{GesVLA: Gesture-Aware Vision-Language-Action Model Embedded Representations}},
  author = {Guo, Wenxuan and Li, Ziyuan and Zhang, Meng and Liu, Yichen and Dong, Yimeng and Xu, Chuxi and Wei, Yunfei and Chen, Ze and Zhou, Erjin and Feng, Jianjiang},
  year = {2026},
  eprint = {2605.22812},
  archivePrefix = {arXiv},
  doi = {10.48550/arXiv.2605.22812},
  howpublished = {\href{https://arxiv.org/abs/2605.22812}{arXiv:2605.22812}}
}

@misc{deictic,
  title = {{DeicticVLA: Unifying Instruction Modes Based on Language and Deictic Gestures in a Single VLA}},
  author = {Yanagida, Kango and Aoki, Tatsuya and Yoshikawa, Yuichiro and Horii, Takato},
  year = {2026},
  eprint = {2608.28108},
  archivePrefix = {arXiv},
  doi = {10.48550/arXiv.2608.28108},
  howpublished = {\href{https://arxiv.org/abs/2608.28108}{arXiv:2608.28108}}
}

@misc{gaze,
  title = {{Gaze2Act: Gaze-Conditioned Vision-Language-Action Policies for Interactive Robot Manipulation}},
  author = {Zuo, Kuangji and Li, Gen and Lyu, Bofan and Lu, Yanshuo and Ma, Boyu and Han, Shijia and Zhou, Xinyu and Yuan, Xichen and Zhou, Chuhao and Bai, Jiaqi and Li, Geng and Yang, Jianfei},
  year = {2026},
  eprint = {2605.30282},
  archivePrefix = {arXiv},
  doi = {10.48550/arXiv.2605.30282},
  howpublished = {\href{https://arxiv.org/abs/2605.30282}{arXiv:2605.30282}}
}

@misc{switchvla,
  title = {{SwitchVLA: Execution-Aware Task Switching for Vision-Language-Action Models}},
  author = {Li, Meng and Zhao, Zhen and Che, Zhengping and Liao, Fei and Wu, Kun and Xu, Zhiyuan and Ren, Pei and Jin, Zhao and Liu, Ning and Tang, Jian},
  year = {2025},
  eprint = {2506.03574},
  archivePrefix = {arXiv},
  doi = {10.48550/arXiv.2506.03574},
  howpublished = {\href{https://arxiv.org/abs/2506.03574}{arXiv:2506.03574}}
}

@inproceedings{libero,
  title = {{LIBERO: Benchmarking Knowledge Transfer for Lifelong Robot Learning}},
  author = {Liu, Bo and Zhu, Yifeng and Gao, Chongkai and Feng, Yihao and Liu, Qiang and Zhu, Yuke and Stone, Peter},
  year = {2023},
  eprint = {2306.03310},
  archivePrefix = {arXiv},
  note = {\href{https://doi.org/10.52202/075280-1939}{doi:10.52202/075280-1939}},
  booktitle = {Advances in Neural Information Processing Systems},
  volume = {36},
  pages = {44776--44791},
  doi = {10.52202/075280-1939}
}

@misc{hribench,
  title = {{HRIBench: Benchmarking Interaction-Centric Human-Robot Collaboration}},
  author = {Liu, Chang and Zhang, Jiawei and Zhang, Tao and Wang, Ye and Zhou, Hongyu and Jin, Qin},
  year = {2026},
  eprint = {2607.13056},
  archivePrefix = {arXiv},
  doi = {10.48550/arXiv.2607.13056},
  howpublished = {\href{https://arxiv.org/abs/2607.13056}{arXiv:2607.13056}}
}

@inproceedings{act,
  author = {Zhao, Tony and Kumar, Vikash and Levine, Sergey and Finn, Chelsea},
  title = {{Learning Fine-Grained Bimanual Manipulation with Low-Cost Hardware}},
  year = {2023},
  doi = {10.15607/rss.2023.xix.016},
  note = {\href{https://doi.org/10.15607/rss.2023.xix.016}{doi:10.15607/rss.2023.xix.016}},
  eprint = {2304.13705},
  archivePrefix = {arXiv},
  booktitle = {Robotics: Science and Systems XIX}
}

@article{diffusion,
  author = {Chi, Cheng and Xu, Zhenjia and Feng, Siyuan and Cousineau, Eric and Du, Yilun and Burchfiel, Benjamin and Tedrake, Russ and Song, Shuran},
  title = {{Diffusion policy: Visuomotor policy learning via action diffusion}},
  year = {2025},
  volume = {44},
  number = {10-11},
  pages = {1684--1704},
  doi = {10.1177/02783649241273668},
  note = {\href{https://doi.org/10.1177/02783649241273668}{doi:10.1177/02783649241273668}},
  eprint = {2303.04137},
  archivePrefix = {arXiv},
  journal = {The International Journal of Robotics Research}
}

@inproceedings{rtc,
  author = {Black, Kevin and Galliker, Manuel and Levine, Sergey},
  title = {{Real-Time Execution of Action Chunking Flow Policies}},
  year = {2025},
  pages = {37596--37620},
  doi = {10.52202/085713-1122},
  note = {\href{https://doi.org/10.52202/085713-1122}{doi:10.52202/085713-1122}},
  eprint = {2506.07339},
  archivePrefix = {arXiv},
  booktitle = {Advances in Neural Information Processing Systems 38}
}

@misc{trainrtc,
  title = {{Training-Time Action Conditioning for Efficient Real-Time Chunking}},
  author = {Black, Kevin and Ren, Allen Z. and Equi, Michael and Levine, Sergey},
  year = {2025},
  eprint = {2512.05964},
  archivePrefix = {arXiv},
  doi = {10.48550/arXiv.2512.05964},
  howpublished = {\href{https://arxiv.org/abs/2512.05964}{arXiv:2512.05964}}
}

@inproceedings{legato,
  author = {Yufeng Liu and Hang Yu and Juntu Zhao and Bocheng Li and Di Zhang and Mingzhu Li and Wenxuan Wu and Yingdong Hu and Junyuan Xie and Junliang Guo and Dequan Wang and Yang Gao},
  title = {{Learning Native Continuation for Action Chunking Flow Policies}},
  year = {2026},
  doi = {10.15607/rss.2026.xxii.058},
  note = {\href{https://doi.org/10.15607/rss.2026.xxii.058}{doi:10.15607/rss.2026.xxii.058}},
  eprint = {2602.12978},
  archivePrefix = {arXiv},
  booktitle = {Robotics: Science and Systems XXII}
}

@misc{cac,
  title = {{Control-Aware Command Generation for Asynchronous Control and Action Inference with Vision-Based Policies towards Fast Execution}},
  author = {Osa, Takayuki and Ota, Kazuki},
  year = {2026},
  eprint = {2611.11089},
  archivePrefix = {arXiv},
  doi = {10.48550/arXiv.2611.11089},
  howpublished = {\href{https://arxiv.org/abs/2611.11089}{arXiv:2611.11089}},
  note = {8th Robot Learning Workshop at NeurIPS 2026}
}

@inproceedings{maluleke2026social,
  title = {{Social Humanoid: Socially Responsive Human-Humanoid Interaction}},
  author = {Maluleke, Vongani H. and Ni, James and Horiuchi, Kie and Wilken, Lea and Lei, Jiahui and Ng, Evonne and Herzig, Roei and Malik, Jitendra and Darrell, Trevor and Kanazawa, Angjoo},
  year = {2026},
  eprint = {2611.08407},
  archivePrefix = {arXiv},
  note = {\href{https://arxiv.org/abs/2611.08407}{arXiv:2611.08407}},
  booktitle = {Conference on Robot Learning}
}

@inproceedings{liang2026adaptive,
  title = {{Adaptive Action Chunking at Inference-time for Vision-Language-Action Models}},
  author = {Liang, Yuanchang and Wang, Xiaobo and Wang, Kai and Wang, Shuo and Peng, Xiaojiang and Chen, Haoyu and Chua, David Kim Huat and Vadakkepat, Prahlad},
  year = {2026},
  eprint = {2604.04161},
  archivePrefix = {arXiv},
  note = {\href{https://arxiv.org/abs/2604.04161}{arXiv:2604.04161}},
  booktitle = {Proceedings of the IEEE/CVF Conference on Computer Vision and Pattern Recognition},
  pages = {20802--20811}
}

@misc{li2026flashvla,
  title = {{FlashVLA: Streaming Action Decoding for Fast and Asynchronous VLA Inference}},
  author = {Li, Zekai and Tang, Jiaming and Liu, Zhijian},
  year = {2026},
  eprint = {2608.27384},
  archivePrefix = {arXiv},
  doi = {10.48550/arXiv.2608.27384},
  howpublished = {\href{https://arxiv.org/abs/2608.27384}{arXiv:2608.27384}}
}

@article{strabala2013handovers,
  author = {Strabala, Kyle Wayne and Lee, Min Kyung and Dragan, Anca Diana and Forlizzi, Jodi Lee and Srinivasa, Siddhartha and Cakmak, Maya and Micelli, Vincenzo},
  title = {{Towards Seamless Human-Robot Handovers}},
  year = {2013},
  volume = {2},
  number = {1},
  pages = {112--132},
  doi = {10.5898/jhri.2.1.strabala},
  note = {\href{https://doi.org/10.5898/jhri.2.1.strabala}{doi:10.5898/jhri.2.1.strabala}},
  journal = {Journal of Human-Robot Interaction}
}

@article{ortenzi2021handovers,
  author = {Ortenzi, Valerio and Cosgun, Akansel and Pardi, Tommaso and Chan, Wesley P. and Croft, Elizabeth and Kulic, Dana},
  title = {{Object Handovers: A Review for Robotics}},
  year = {2021},
  volume = {37},
  number = {6},
  pages = {1855--1873},
  doi = {10.1109/tro.2021.3075365},
  note = {\href{https://doi.org/10.1109/tro.2021.3075365}{doi:10.1109/tro.2021.3075365}},
  journal = {IEEE Transactions on Robotics}
}

@article{iori2023reactive,
  author = {Iori, Francesco and Perovic, Gojko and Cini, Francesca and Mazzeo, Angela and Falotico, Egidio and Controzzi, Marco},
  title = {{DMP-Based Reactive Robot-to-Human Handover in Perturbed Scenarios}},
  year = {2023},
  volume = {15},
  number = {2},
  pages = {233--248},
  doi = {10.1007/s12369-022-00960-4},
  note = {\href{https://doi.org/10.1007/s12369-022-00960-4}{doi:10.1007/s12369-022-00960-4}},
  journal = {International Journal of Social Robotics}
}

@article{prasad2022handshaking,
  author = {Prasad, Vignesh and Stock-Homburg, Ruth and Peters, Jan},
  title = {{Human-Robot Handshaking: A Review}},
  year = {2022},
  volume = {14},
  number = {1},
  pages = {277--293},
  doi = {10.1007/s12369-021-00763-z},
  note = {\href{https://doi.org/10.1007/s12369-021-00763-z}{doi:10.1007/s12369-021-00763-z}},
  journal = {International Journal of Social Robotics}
}

@article{flash,
  author = {Flash, T and Hogan, N},
  title = {{The coordination of arm movements: an experimentally confirmed mathematical model}},
  year = {1985},
  volume = {5},
  number = {7},
  pages = {1688--1703},
  doi = {10.1523/jneurosci.05-07-01688.1985},
  note = {\href{https://doi.org/10.1523/jneurosci.05-07-01688.1985}{doi:10.1523/jneurosci.05-07-01688.1985}},
  journal = {The Journal of Neuroscience}
}

@inproceedings{cakmak,
  author = {Cakmak, Maya and Srinivasa, Siddhartha S. and Lee, Min Kyung and Kiesler, Sara and Forlizzi, Jodi},
  title = {{Using spatial and temporal contrast for fluent robot-human hand-overs}},
  year = {2011},
  pages = {489--496},
  doi = {10.1145/1957656.1957823},
  note = {\href{https://doi.org/10.1145/1957656.1957823}{doi:10.1145/1957656.1957823}},
  booktitle = {Proceedings of the 6th international conference on Human-robot interaction}
}

@inproceedings{black2025pi0,
  author = {Kevin Black and Noah Brown and Danny Driess and Adnan Esmail and Michael Robert Equi and Chelsea Finn and Niccolo Fusai and Lachy Groom and Karol Hausman and Brian Ichter and Szymon Jakubczak and Tim Jones and Liyiming Ke and Sergey Levine and Adrian Li-Bell and Mohith Mothukuri and Suraj Nair and Karl Pertsch and Lucy Xiaoyang Shi and Laura Smith and James Tanner and Quan Vuong and Anna Walling and Haohuan Wang and Ury Zhilinsky},
  title = {{$\pi_0$: A Vision-Language-Action Flow Model for General Robot Control}},
  year = {2025},
  doi = {10.15607/rss.2025.xxi.010},
  note = {\href{https://doi.org/10.15607/rss.2025.xxi.010}{doi:10.15607/rss.2025.xxi.010}},
  eprint = {2410.24164},
  archivePrefix = {arXiv},
  booktitle = {Robotics: Science and Systems XXI}
}

@inproceedings{octo2024,
  author = {Dibya Ghosh and Homer Rich Walke and Karl Pertsch and Kevin Black and Oier Mees and Sudeep Dasari and Joey Hejna and Tobias Kreiman and Charles Xu and Jianlan Luo and You Liang Tan and Lawrence Yunliang Chen and Quan Vuong and Ted Xiao and Pannag R Sanketi and Dorsa Sadigh and Chelsea Finn and Sergey Levine},
  title = {{Octo: An Open-Source Generalist Robot Policy}},
  year = {2024},
  doi = {10.15607/rss.2024.xx.090},
  note = {\href{https://doi.org/10.15607/rss.2024.xx.090}{doi:10.15607/rss.2024.xx.090}},
  eprint = {2405.12213},
  archivePrefix = {arXiv},
  booktitle = {Robotics: Science and Systems XX}
}

@article{mees2022calvin,
  author = {Mees, Oier and Hermann, Lukas and Rosete-Beas, Erick and Burgard, Wolfram Burgard},
  title = {{CALVIN: A Benchmark for Language-Conditioned Policy Learning for Long-Horizon Robot Manipulation Tasks}},
  year = {2022},
  volume = {7},
  number = {3},
  pages = {7327--7334},
  doi = {10.1109/lra.2022.3180108},
  note = {\href{https://doi.org/10.1109/lra.2022.3180108}{doi:10.1109/lra.2022.3180108}},
  eprint = {2112.03227},
  archivePrefix = {arXiv},
  journal = {IEEE Robotics and Automation Letters}
}

@inproceedings{berscheid2021jerk,
  author = {Berscheid, Lars and Kroeger, Torsten},
  title = {{Jerk-limited Real-time Trajectory Generation with Arbitrary Target States}},
  year = {2021},
  doi = {10.15607/rss.2021.xvii.015},
  note = {\href{https://doi.org/10.15607/rss.2021.xvii.015}{doi:10.15607/rss.2021.xvii.015}},
  eprint = {2105.04830},
  archivePrefix = {arXiv},
  booktitle = {Robotics: Science and Systems XVII}
}

@inproceedings{ichter2023saycan,
  title = {{Do As I Can, Not As I Say: Grounding Language in Robotic Affordances}},
  author = {Ichter, Brian and Brohan, Anthony and Chebotar, Yevgen and Finn, Chelsea and Hausman, Karol and Herzog, Alexander and Ho, Daniel and Ibarz, Julian and Irpan, Alex and Jang, Eric and Julian, Ryan and Kalashnikov, Dmitry and Levine, Sergey and Lu, Yao and Parada, Carolina and Rao, Kanishka and Sermanet, Pierre and Toshev, Alexander T and Vanhoucke, Vincent and Xia, Fei and Xiao, Ted and Xu, Peng and Yan, Mengyuan and Brown, Noah and Ahn, Michael and Cortes, Omar and Sievers, Nicolas and Tan, Clayton and Xu, Sichun and Reyes, Diego and Rettinghouse, Jarek and Quiambao, Jornell and Pastor, Peter and Luu, Linda and Lee, Kuang-Huei and Kuang, Yuheng and Jesmonth, Sally and Joshi, Nikhil J. and Jeffrey, Kyle and Ruano, Rosario Jauregui and Hsu, Jasmine and Gopalakrishnan, Keerthana and David, Byron and Zeng, Andy and Fu, Chuyuan Kelly},
  year = {2023},
  pages = {287--318},
  volume = {205},
  booktitle = {Proceedings of The 6th Conference on Robot Learning},
  series = {Proceedings of Machine Learning Research},
  eprint = {2204.01691},
  archivePrefix = {arXiv},
  note = {\href{https://proceedings.mlr.press/v205/ichter23a.html}{PMLR}}
}

@inproceedings{jang2022bcz,
  title = {{BC-Z: Zero-Shot Task Generalization with Robotic Imitation Learning}},
  author = {Jang, Eric and Irpan, Alex and Khansari, Mohi and Kappler, Daniel and Ebert, Frederik and Lynch, Corey and Levine, Sergey and Finn, Chelsea},
  year = {2022},
  pages = {991--1002},
  volume = {164},
  booktitle = {Proceedings of the 5th Conference on Robot Learning},
  series = {Proceedings of Machine Learning Research},
  note = {\href{https://proceedings.mlr.press/v164/jang22a.html}{PMLR}}
}

@inproceedings{rt2,
  title = {{RT-2: Vision-Language-Action Models Transfer Web Knowledge to Robotic Control}},
  author = {Zitkovich, Brianna and Yu, Tianhe and Xu, Sichun and Xu, Peng and Xiao, Ted and Xia, Fei and Wu, Jialin and Wohlhart, Paul and Welker, Stefan and Wahid, Ayzaan and Vuong, Quan and Vanhoucke, Vincent and Tran, Huong and Soricut, Radu and Singh, Anikait and Singh, Jaspiar and Sermanet, Pierre and Sanketi, Pannag R. and Salazar, Grecia and Ryoo, Michael S. and Reymann, Krista and Rao, Kanishka and Pertsch, Karl and Mordatch, Igor and Michalewski, Henryk and Lu, Yao and Levine, Sergey and Lee, Lisa and Lee, Tsang-Wei Edward and Leal, Isabel and Kuang, Yuheng and Kalashnikov, Dmitry and Julian, Ryan and Joshi, Nikhil J. and Irpan, Alex and Ichter, Brian and Hsu, Jasmine and Herzog, Alexander and Hausman, Karol and Gopalakrishnan, Keerthana and Fu, Chuyuan and Florence, Pete and Finn, Chelsea and Dubey, Kumar Avinava and Driess, Danny and Ding, Tianli and Choromanski, Krzysztof Marcin and Chen, Xi and Chebotar, Yevgen and Carbajal, Justice and Brown, Noah and Brohan, Anthony and Arenas, Montserrat Gonzalez and Han, Kehang},
  year = {2023},
  pages = {2165--2183},
  volume = {229},
  booktitle = {Proceedings of The 7th Conference on Robot Learning},
  series = {Proceedings of Machine Learning Research},
  eprint = {2307.15818},
  archivePrefix = {arXiv},
  note = {\href{https://proceedings.mlr.press/v229/zitkovich23a.html}{PMLR}}
}

@misc{openrail,
  author = {Zhao, Yongsheng and Zhao, Lei and Cheng, Baoping and Yao, Gongxin and Wen, Xuanzhang and Gao, Han},
  title = {{Open-RAIL}},
  year = {2026},
  howpublished = {Software and documentation, repository {CMCC-TAO/open-rail}}
}

@misc{gr00t15,
  author = {{NVIDIA}},
  title = {{GR00T N1.5-3B model card}},
  year = {2025},
  howpublished = {\href{https://huggingface.co/nvidia/GR00T-N1.5-3B/blob/f598c6fce2aa4dd5d412c26a3182d08532f44f7e/README.md}{Hugging Face, revision f598c6f}}
}

@misc{gr00t16,
  author = {{NVIDIA}},
  title = {{GR00T N1.6-3B model card}},
  year = {2025},
  howpublished = {\href{https://huggingface.co/nvidia/GR00T-N1.6-3B/blob/d0814e7ecb19202e7c8468b46098b0b7ef3a6d61/README.md}{Hugging Face, revision d0814e7}}
}

@misc{gr00t17,
  author = {{NVIDIA}},
  title = {{GR00T N1.7-3B model card}},
  year = {2026},
  howpublished = {\href{https://huggingface.co/nvidia/GR00T-N1.7-3B/blob/2fc962b973bccdd5d8ce4f67cc63b264d6886495/README.md}{Hugging Face, revision 2fc962b}}
}

@IEEEtranBSTCTL{gilbibformat,
  CTLuse_forced_etal = {yes},
  CTLmax_names_forced_etal = {2},
  CTLnames_show_etal = {1},
  CTLdash_repeated_names = {no}
}
\onecolumn
\appendix
\small
\section{Implementation Details}\label{app:implementation}
\subsection{Reference derivatives and command state}\label{app:gains}
The tracker estimates velocity by backward differences and acceleration by centered differences of reference velocities. Endpoint derivatives copy the nearest interior estimates. The default gains are $(K_p,K_d,K_{f,v},K_{f,a})=(10,4,2.5,0.3)$. Velocity and acceleration bounds have units of rad/s and rad/s$^2$ for angular coordinates. For Ti5 finger commands on the 0--1000 scale, the corresponding units are hardware units/s and hardware units/s$^2$.

\subsection{Adaptive quintic transition}
Let $N$ be the complete resampled chunk length and $i^\star$ the aligned starting index. Differences $\Delta q$, $\Delta v$, and $\Delta a$ compare the first aligned reference state with the active command state. The automatic transition ratio is
\begin{align}
\alpha&=\min\bigl\{1,\;0.25+\|\Delta q\|_2+0.75\|\Delta v\|_2+0.15\|\Delta a\|_2\bigr\},\\
N_{\rm tr}&=\min\{\lfloor N\alpha\rfloor,N-i^\star\}.
\end{align}
The implementation skips transition construction when $N_{\rm tr}\leq1$. The norms use the configured joint-coordinate units.

The quintic $p(t)$ matches the active and reference boundary states over polynomial duration $T=N_{\rm tr}h$:
\begin{equation}
(p,\dot p,\ddot p)\big|_{t=0}=(q_0,v_0,a_0),\qquad
(p,\dot p,\ddot p)\big|_{t=T}=(q_f,v_f,a_f).
\end{equation}
For normalized phase $u=t/T$, sample $j=0,\ldots,N_{\rm tr}-1$ evaluates $p(Tu_j)$ at $u_j=j/(N_{\rm tr}-1)$ (Eq.~\eqref{eq:mj}). The stored commands span $(N_{\rm tr}-1)h$ at spacing $h$. For the default tail threshold $u_b=0.7$,
\begin{equation}
\beta(u)=\begin{cases}0,&u\leq u_b,\\
(u-u_b)/(1-u_b),&u>u_b.
\end{cases}
\end{equation}
The minimum-jerk boundary solution applies to the quintic segment before tail blending.

\section{Execution Measurement Protocol}\label{app:measurement}
\subsection{Events and human onset}\label{app:visible}
We analyzed gesture changes in one continuous multi-cue recording per model and execution configuration. We paired detectable command onsets with human cues bracketed by video frames $[t_h^-,t_h^+]$ (Eq.~\eqref{eq:latency}). Typical annotation intervals were 67\,ms for clear cues and 333\,ms for coarse cues, with a maximum of 665\,ms.

With the stricter visible-cue filter, mean command-onset delays measured from $t_h^+$ for Sync and Async+SV are 617 and 543\,ms for \piModel{} and 661 and 351\,ms for N1.7. Under asynchronous inference the corresponding N1.7 comparison is 351\,ms with SV and 381\,ms with MJ.

\subsection{Command onset and progression}
For six-dimensional hand command $c(t)$, preceding baseline $b$, and new target template $r$, projected progress is
\begin{equation}
p_{\rm prog}(t)=\frac{(c(t)-b)^\top(r-b)}{\|r-b\|_2^2}.
\end{equation}
A measurable transition requires $r\ne b$. For onset detection, the hand command is projected onto the unit vector from the baseline hand shape to the target shape. The detector estimates baseline velocity $m$ and its median absolute deviation (MAD) from 400 to 50\,ms before the search window. The speed threshold in hardware units/s is $\max(0,m)+\max(8,6\max(1,1.4826\,\mathrm{MAD}))$. Three consecutive samples must exceed it, with more than 12 units of projected displacement within 0.25\,s. The dimensionless progress above is used for rise time and overshoot.

Rise time spans the first interpolated crossings of 10\% and 90\% progress. Cue-to-90\% time starts at $t_h^+$. Projected overshoot is the maximum positive excess above unit progress during the first 1.5\,s after the 90\% crossing, bounded by the event window.

\subsection{Tracking and holding}
For command $c$ and measured state $z$, the fitted constant lag is
\begin{equation}
\tau^\star=\underset{\tau\in\{0,5,\ldots,295\}\,\mathrm{ms}}{\arg\min}
\operatorname{MSE}\bigl(z(t),c(t-\tau)\bigr).
\end{equation}
Finger RMS is the root-mean-square tracking residual at the fitted lag, using five feedback coordinates (thumb rotation excluded) on the hardware scale of 0--1000. Command progress and command holding use all six command coordinates, whereas measured-state holding uses the five feedback coordinates.

For can reaches, forward kinematics maps commanded and measured joints to Cartesian position. Speed and lag-compensated RMS are computed over moving samples. Holding variability is the within-segment standard deviation.

\setlength{\intextsep}{5pt}\setlength{\floatsep}{5pt}\section{Additional Execution Diagnostics}\label{app:diagnostics}
Table~\ref{tab:timing} gives update intervals. Table~\ref{tab:finger} reports finger tracking and holding under Sync and Async+SV. Table~\ref{tab:bottle} reports arm tracking during can reaches. In these recordings, redirection is detected from sustained command velocity toward the final commanded grasp location (three samples above 0.03\,m/s). Reaches already moving in that direction before the cue are excluded. Times use the nominal 30\,Hz recording interval.

\par\medskip\noindent\begin{minipage}{\textwidth}\centering\smalltable\captionsetup{type=table}
\caption{Median client log intervals for Sync and Async+SV in the hand task. Processing runs from local observation packaging to the start of inter-chunk fusion. Update is the interval between corresponding log entries.}\label{tab:timing}
\begin{tabular}{@{}llrr@{}}\toprule
Model & Execution & Processing (ms) & Update (ms)\\\midrule
\piModel & Sync & 304 & 1,076\\
\piModel & Async+SV & 306 & 306\\
N1.7 & Sync & 162 & 1,096\\
N1.7 & Async+SV & 154 & 154\\\bottomrule
\end{tabular}\end{minipage}\par

\par\medskip\noindent\begin{minipage}{\textwidth}\centering\smalltable\captionsetup{type=table}
\caption{Finger tracking and holding under Sync and Async+SV. Residual and variability are in hardware units (0--1000 scale). Tracking and measured-state holding use five channels; command holding uses six.}\label{tab:finger}
\begin{tabular}{@{}llrrrr@{}}\toprule
Model & Execution & Fitted lag (ms) & Lag-comp. RMS & Command holding & State holding\\\midrule
\piModel & Sync & 80 & 13.8 & 9.6 & 5.8\\
\piModel & Async+SV & 85 & 10.0 & 8.5 & 4.8\\
N1.7 & Sync & 80 & 11.3 & 7.4 & 3.1\\
N1.7 & Async+SV & 80 & 11.3 & 7.5 & 4.4\\\bottomrule
\end{tabular}\end{minipage}\par
\par\medskip\noindent\begin{minipage}{\textwidth}\centering\smalltable\captionsetup{type=table}
\caption{Reaches toward a newly indicated can. Onset is the mean command redirection delay. Fitted lag, mean speed, and lag-compensated RMS use moving samples.}\label{tab:bottle}
\begin{tabular}{@{}llrrrrr@{}}\toprule
Model & Execution & Onset (ms) & Lag (ms) & Speed (mm/s) & RMS (mm) & RMS/speed (ms)\\\midrule
\piModel & Sync & 977 & 145 & 133 & 6.5 & 49\\
 & Async+SV & 607 & 155 & 109 & 2.3 & 21\\
 & Async+MJ & 521 & 135 & 151 & 8.4 & 56\\
\midrule
N1.7 & Sync & 517 & 150 & 128 & 7.4 & 58\\
 & Async+SV & 441 & 150 & 114 & 2.9 & 26\\
 & Async+MJ & 426 & 140 & 129 & 3.5 & 27\\\bottomrule
\end{tabular}\end{minipage}\par

\FloatBarrier

\section{Robot Platforms and E1 Workspace}\label{app:workspace}
\noindent\begin{minipage}{\textwidth}\centering
\includegraphics[width=\textwidth]{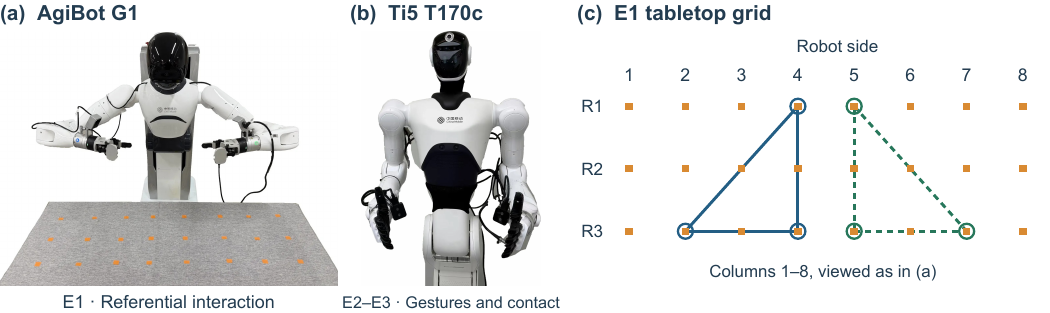}
\captionof{figure}{\textbf{Robot platforms and E1 target locations.} In (c), rows run outward from the AgiBot and columns run left to right as in (a). C23 denotes column 2, row 3. For static grasp, one target and three distractors occupy alternating columns of one row. For re-pointing, each triangle edge connects two circled sites tested in both directions. The solid triangle joins C23, C41, and C43, and the dashed triangle joins C51, C53, and C73.}\label{fig:workspace}
\end{minipage}

\end{document}